\documentclass[lettersize,journal]{IEEEtran}
\usepackage{algorithm}
\usepackage{algpseudocodex}
\algrenewcommand\algorithmicrequire{\textbf{Input:}}
\algrenewcommand\algorithmicensure{\textbf{Output:}}
\algrenewcommand{\algorithmiccomment}[1]{\hfill #1}
\algnewcommand{\LineComment}[1]{\State \textcolor{gray}{\textit{// #1}}}

\usepackage{amsmath,amssymb}
\usepackage{amsthm}
\usepackage{array}
\usepackage{textcomp}
\usepackage{stfloats}
\usepackage{url}
\usepackage{verbatim}
\usepackage{graphicx}
\usepackage{subcaption}					
\usepackage{cite}
\usepackage{enumitem}
\usepackage{xcolor}
\usepackage{tikz}
\usepackage{float}
\usepackage{booktabs}
\usepackage{multirow}
\usepackage{siunitx}
\usepackage{pifont}
\usepackage{makecell}
\newcommand{\cmark}{\textcolor{green!55!black}{\ding{51}}}
\newcommand{\xmark}{\textcolor{red!70!black}{\ding{55}}}
\usepackage{pgfplots}
\pgfplotsset{compat=newest}
\pgfplotsset{plot coordinates/math parser=false}

\newtheorem{proposition}{Proposition}
\usepackage{hyperref}
\usepackage{bm}

\usepackage{booktabs}
\usepackage{tabularx}
\usepackage{array}

\colorlet{revcol}{black!80!black}
\newcommand{\rev}[1]{{\color{revcol}#1}}
\usepackage{threeparttable}

\def\BibTeX{{\rm B\kern-.05em{\sc i\kern-.025em b}\kern-.08em
    T\kern-.1667em\lower.7ex\hbox{E}\kern-.125emX}}

\begin{document}

\title{\textbf{CASTOR}: Collision-Aware Sampling-based Trajectory Optimization with Replanning}

\author{
Manh Cuong Nguyen$^\dagger$, Duc Cuong Vu$^\dagger$, \IEEEmembership{Graduate Student Member, IEEE},\\
Dinh Hieu Pham, and Minh Nhat Vu, \IEEEmembership{Member, IEEE}
\thanks{Manuscript received: July 12, 2026; Revised: October 22, 2026; Accepted: November 30, 2026. This paper was recommended for publication by Editor Julia Borras Sol upon evaluation of the Associate Editor and Reviewers' comments. }
\thanks{$^\dagger$Manh Cuong Nguyen and Duc Cuong Vu contributed equally to this work.}
\thanks{Manh Cuong Nguyen is with Center for Environmental Intelligence (CEI), VinUniversity, Hanoi 100000, Vietnam}
\thanks{Duc Cuong Vu is with School of Electrical and Electronic Engineering (EEE), Nanyang Technological University (NTU), Singapore 639798.}
\thanks{Dinh Hieu Pham is with School of Electrical and Electronic Engineering, Hanoi Unviersity of Science and Technology, Hanoi 100000, Vietnam.}
\thanks{Minh Nhat Vu is with the Center for AI Research (CAIR), VinUniversity, Hanoi 100000, Vietnam (e-mail: minh.vn@vinuni.edu.vn).}
\thanks{Corresponding author: Minh Nhat Vu.}
\thanks{Digital Object Identifier (DOI): see top of this page.}
}

\markboth
{IEEE ROBOTICS AND AUTOMATION LETTERS. PREPRINT VERSION. ACCEPTED NOVEMBER, 2026}
{NGUYEN \MakeLowercase{\textit{et al.}}: CASTOR: Collision-Aware Sampling-Based Trajectory Optimization with Replanning}

\pagestyle{headings}

\IEEEaftertitletext{\vspace{-1\baselineskip}}
\maketitle

\begin{abstract}
Real-time motion planning for high-degree-of-freedom manipulators in changing environments requires collision avoidance, dynamic feasibility, and computational efficiency simultaneously. This paper presents \emph{CASTOR}, a CPU-based motion planning framework that couples vector-accelerated sampling-based global planning (VAMP), {which checks collisions directly against point clouds,} with a {receding-horizon} jerk-constrained trajectory optimization (TO). The TO is built on a triple-integrator model with a hat-basis {jerk parameterization and uses the model's exact affine discretization, so the optimized states coincide with the executed reference; inter-sample bounds give margins under which the joint limits hold in continuous time, and the torque limits carry a margin for the feedback part of the controller. Collision avoidance is not imposed inside the TO: the optimized trajectory is checked against the point cloud with inflated robot spheres, and a detected collision triggers a jerk-limited stop and global replanning.} A waypoint stride {acts as a time scaling of the global path.} Experiments in simulation and on a 7-DoF humanoid manipulator arm {in dense point-cloud scenes show TO solve times well within the control period and smooth execution without collisions for static and added obstacles, while experiments with moving obstacles characterize the operating range of the reactive scheme.} The experimental videos are available at \texttt{castor-demos.github.io}.
\end{abstract}


\section{Introduction}
Motion planning for robotic manipulators remains a fundamental challenge, particularly in dynamic and unstructured environments such as industrial kitting \cite{umay2025integrated, jin2025comprehensive}, human-robot interaction \cite{feng2025towards}, and warehouse automation \cite{yan2025multi}. In these scenarios, robots must generate collision-free, dynamically feasible trajectories in real time while reacting to continuously changing targets and environmental conditions.

{Sampling-based planners such as Rapidly-exploring Random Trees (RRT) \cite{kuffner2000rrt, choset2005principles} and Vector-Accelerated Motion Planning (VAMP) \cite{thomason2024motions} find collision-free paths quickly in high-dimensional spaces, but these paths are piecewise linear and ignore dynamic constraints.} Optimization-based approaches generate smooth and dynamically feasible trajectories, but their computational cost limits real-time use \cite{10542105, vu2025glocal}.

This paper proposes \emph{CASTOR} (Collision-Aware Sampling-based Trajectory Optimization with Replanning). {A collision-free path from VAMP is tracked by a receding-horizon trajectory optimization (TO) with a jerk-controlled model, which produces smooth references that respect joint and torque limits. Collision avoidance is not a constraint of the TO; it is enforced by checking the optimized trajectory and replanning. CASTOR builds on existing components, namely VAMP, Collision-Affording Point Trees (CAPT) \cite{ramsey2024collision}, a collision-aware inverse kinematics (IK) solver, and computed torque control, and we separate our algorithmic contributions from this integration:}
\begin{itemize}
    \item {An exact affine discretization of the triple integrator under hat-basis jerk, used as the TO dynamics, with inter-sample bounds that give the margins under which the joint limits of the executed reference hold in continuous time, and a torque margin that covers the feedback part of the computed torque command.}

    \item {A collision-check-and-replan scheme whose sampled check uses sphere inflations derived from the inter-sample bounds, combined with a jerk-limited stop during replanning, and a waypoint stride analyzed as a time scaling of the global path.}

    \item {A CPU-only implementation, validated in simulation and on a 7-DoF humanoid manipulator arm against GPU and CPU baselines, in dense point-cloud scenes, and with obstacles that are added or moved during execution.}
\end{itemize}

The remainder of this paper is organized as follows. Sections II and III review related work and preliminaries, respectively. Section IV presents the \emph{CASTOR} framework, followed by experimental validation in Section V. Finally, Section VI concludes the paper.
\section{Related works}

\textit{Sampling-Based Motion Planning:} Sampling-based motion planning methods, such as Rapidly-exploring Random Trees (RRT)~\cite{kuffner2000rrt} and Probabilistic Roadmaps (PRM)~\cite{karaman2011sampling}, have been widely adopted for solving high-dimensional planning problems. Extensions such as RRT* further improve path optimality, while recent approaches, including VAMP~\cite{thomason2024motions, wilson2025aorrtc} with the support of {CAPT} \cite{ramsey2024collision}, provide fast and reliable collision-free planning. {Classical collision checkers such as the Flexible Collision Library (FCL) \cite{pan2012fcl} operate on meshes and bounding-volume hierarchies, whereas CAPT answers sphere queries directly against point clouds.} These methods typically generate piecewise-linear paths that do not consider velocity, acceleration, or torque limits. {Such paths can be smoothed afterwards}, for example through $\mathcal{C}^2$-continuous B-splines~\cite{pan2012collision}, but the result remains purely kinematic.

\textit{Optimization-Based Trajectory Planning:} Optimization-based approaches, such as CHOMP~\cite{zucker2013chomp}, STOMP~\cite{kalakrishnan2011stomp}, and TrajOpt~\cite{schulman2014motion}, generate smooth and constraint-aware trajectories by directly formulating motion planning as an optimization problem. In addition, model predictive control (MPC) and direct collocation techniques enable the generation of dynamically feasible trajectories by explicitly incorporating system dynamics~\cite{10542105, pham2025cbfs}. These approaches often involve solving complex nonlinear optimization problems, which limits their applicability in real-time scenarios with complex obstacle geometries.


\begin{table}[]
\centering
\caption{Feature comparison of CASTOR against representative motion planning methods.}
\label{tab:compare}
\setlength{\tabcolsep}{2pt}
\renewcommand{\arraystretch}{1.1}
\begin{tabular}{l ccccc}
\toprule
Method & \makecell{Hard jerk\\bounds} & \makecell{Global\\search} & \makecell{Dynamics\\constr.} & \makecell{Online\\replan.} & {\makecell{Collision\\in opt.}} \\
\midrule
RRT*\,\cite{karaman2011sampling}\,+\,TOPPRA\,\cite{pham2018new}      & \xmark & \cmark & \xmark & \xmark & {\xmark} \\
CHOMP\,\cite{zucker2013chomp}\,/\,TrajOpt\,\cite{schulman2014motion} & \xmark & \xmark & \xmark & \xmark & {\cmark} \\
STORM\,\cite{bhardwaj2022storm}                                     & \xmark & \xmark & \cmark & \cmark & {\cmark} \\
VAMP\,\cite{thomason2024motions}                                    & \xmark & \cmark & \xmark & \cmark & {\xmark} \\
cuRobo\,\cite{sundaralingam2023curobo}                              & \xmark & \cmark & \xmark & \cmark & {\cmark} \\
\textbf{CASTOR (ours)}                                              & \cmark & \cmark & \cmark & \cmark & {\xmark} \\
\bottomrule
\end{tabular}
\end{table}

\textit{Positioning of CASTOR:} Reactive model predictive controllers such as MPPI-based STORM~\cite{bhardwaj2022storm} embed the system dynamics and replan online, but rely on local rollouts and can be trapped in local minima in cluttered scenes. GPU-accelerated motion generators such as cuRobo~\cite{sundaralingam2023curobo} achieve global, near-real-time planning, yet they enforce smoothness through soft jerk penalties, operate on a signed distance field (SDF) built from the sensor data, and require GPU hardware. VAMP~\cite{thomason2024motions} queries point clouds directly via CAPT and provides fast global search, but returns piecewise-linear paths. {As Table~\ref{tab:compare} shows, CASTOR combines \rev{hard jerk bounds}, global search, torque constraints, and online replanning on point clouds without an SDF. Unlike CHOMP, TrajOpt, STORM, and cuRobo, it does not include collisions in the optimization; this keeps the TO small and of fixed structure, while safety relies on the global path, the post-optimization check, and replanning (Section~\ref{sec:collision}).}

\section{Preliminaries}
{\emph{Notation.} $\|\cdot\|$ is the Euclidean norm, $\|\cdot\|_\infty$ the maximum norm, and $\|\mathbf{v}\|_{\mathbf{W}}^2 = \mathbf{v}^\top\mathbf{W}\mathbf{v}$; vector inequalities and absolute values act element-wise. The measured joint state is $(\mathbf{q}, \dot{\mathbf{q}})$, the TO reference state is $\mathbf{x}_r = [\mathbf{q}_r^\top, \dot{\mathbf{q}}_r^\top, \ddot{\mathbf{q}}_r^\top]^\top$, and the waypoint state from the global path is $\mathbf{x}_w$, defined analogously. Superscript $(k)$ denotes TO node $k$ at time $t_k = k\Delta t$.}

\subsection{Dynamical representation and control}
In this work, the dynamics of an $n$-DOF robotic manipulator are described using the Euler-Lagrange formulation as follows
\begin{align}
        \mathbf{M}(\mathbf{q})\ddot{\mathbf{q}}
    + \mathbf{C}(\mathbf{q}, \dot{\mathbf{q}})\dot{\mathbf{q}}
    + \mathbf{G}(\mathbf{q})
    + \mathbf{D}(\dot{\mathbf{q}})
    = \boldsymbol{\tau},
\end{align}
where $\boldsymbol{\tau} \in \mathbb{R}^{n}$ is the control input, $\mathbf{M}(\mathbf{q}) \in \mathbb{R}^{n\times n}$ is the mass matrix, $\mathbf{C}(\mathbf{q}, \dot{\mathbf{q}}) \in \mathbb{R}^{n\times n}$ is the Coriolis matrix, $\mathbf{G}(\mathbf{q}) \in \mathbb{R}^{n}$ and $\mathbf{D}(\dot{\mathbf{q}}) \in \mathbb{R}^{n}$ are the gravity vector and friction terms, respectively.

For trajectory tracking, the control input is designed using the Computed Torque Control (CTC) approach \cite{siciliano2009robotics}
\begin{align}\label{eq:ctc}
    \boldsymbol{\tau}
    &= \mathbf{M}(\mathbf{q})\big(
        \ddot{\mathbf{q}}_r
        - \mathbf{K}_1(\mathbf{q} - \mathbf{q}_r)
        - \mathbf{K}_2(\dot{\mathbf{q}} - \dot{\mathbf{q}}_r)
    \big) \notag \\
    &\quad + \mathbf{C}(\mathbf{q}, \dot{\mathbf{q}})\dot{\mathbf{q}}
    + \mathbf{G}(\mathbf{q})
    + \mathbf{D}(\dot{\mathbf{q}}),
\end{align}
where $\mathbf{K}_1$, $\mathbf{K}_2$ are positive definite gain matrices. {With an exact model and no actuator saturation, the error $\mathbf{e} = \mathbf{q} - \mathbf{q}_r$ obeys $\ddot{\mathbf{e}} + \mathbf{K}_2\dot{\mathbf{e}} + \mathbf{K}_1\mathbf{e} = \mathbf{0}$ and converges exponentially; with model mismatch it stays bounded but does not vanish in general.}

\subsection{Collision-aware Motion Planning}
Given a desired end-effector pose and an obstacle point cloud, a collision-aware IK solver computes a collision-free goal configuration $\mathbf{q}_g$; any such solver can be used. Collision queries use CAPT \cite{ramsey2024collision}, a $k$-d tree with affordance sets for branch-free traversal. VAMP \cite{thomason2024motions} then exploits SIMD vectorization of forward kinematics and collision checking to compute a collision-free {path} to $\mathbf{q}_g$.

\subsection{Jerk Interpolation}
{Differentiating the inverse dynamics gives $\dot{\boldsymbol{\tau}} = \mathbf{M}\dddot{\mathbf{q}} + \dot{\mathbf{M}}\ddot{\mathbf{q}} + \tfrac{d}{dt}(\mathbf{C}\dot{\mathbf{q}} + \mathbf{G} + \mathbf{D})$, so the jerk is one of several terms that determine the torque rate. Bounding it limits this contribution, and smooth jerk avoids exciting unmodeled structural modes.} By treating jerk as the control input and explicitly bounding it, the resulting motion achieves $\mathcal{C}^2$ continuity in joint position while keeping the trajectory dynamics linear in the decision variables.

To this end, the per-joint motion is described by a triple-integrator model whose state stacks position, velocity, and acceleration $\mathbf{p} = [p,\ \dot{p},\ \ddot{p}]^\top$, with $\dot{\mathbf{p}}(t) = \mathbf{A}\mathbf{p}(t) + \mathbf{B}\,\dddot{p}(t)$, {where $\mathbf{A}$ has ones on the first superdiagonal and zeros elsewhere and $\mathbf{B} = [0,0,1]^\top$.} Rather than treating jerk as piecewise constant, the profile is parameterized over a finite horizon $N {\Delta t}$ using hat (piecewise-linear) basis functions $H_i(t)$ \cite{oelerich2025boundmpc},
\begin{equation}\label{eqn:jerk_input}
\dddot{p}(t) = \sum_{i=0}^{N} H_i(t)\, j_i , \quad {t \in [0, N\Delta t],}
\end{equation}
where each $H_i$ is the unit triangular function centered at {$t_i$}, vanishing at all other nodes and forming a partition of unity. The jerk thus varies continuously and piecewise linearly between the nodal values $j_i$, which are the decision variables of the optimization. {Because $H_i \geq 0$ and $\sum_i H_i = 1$, $|\dddot{p}(t)| \leq \max_i |j_i|$.} Integrating gives the closed-form trajectory
\begin{equation}\label{eqn:jerk}
\mathbf{p}(t) = \mathbf{p}(0) + \int_0^t \mathbf{A}\mathbf{p}(\tau)\, d\tau
+ \sum_{i=0}^{N} \left( \int_0^t \mathbf{B} H_i(\tau)\, d\tau \right)j_i,
\end{equation}
which is affine in the jerk samples and is used to reconstruct the position, velocity, and acceleration references at any query time.

\section{Collision-aware motion planning}

\subsection{Motion Planning under Waypoint Guidance}

Let the collision-free path generated by VAMP be denoted as $\mathcal{Q} = \{\mathbf{q}_w^{(i)}\}_{i=1}^{N_{\mathrm{vamp}}}$. {It is collision-free with respect to the point cloud used for planning, but piecewise linear and without timing, so it is tracked by a jerk-controlled TO.}

{\subsubsection{Reference construction}
VAMP returns geometric waypoints without timing. The path is densified by linear interpolation so that consecutive waypoints differ by at most $\delta_w$rad in $\|\cdot\|_\infty$, and consecutive waypoints are assigned a nominal time spacing $\Delta t_w$. At path index $i$, the TO receives the strided window $\tilde{\mathbf{q}}_w^{(l)} = \mathbf{q}_w^{(\min(i+\sigma l,\,N_{\mathrm{vamp}}))}$, $l = 0,\dots,N$, with stride $\sigma \in \mathbb{N}$. Velocity and acceleration references are central differences on the TO grid, $\tilde{\dot{\mathbf{q}}}_w^{(l)} = (\tilde{\mathbf{q}}_w^{(l+1)} - \tilde{\mathbf{q}}_w^{(l-1)})/(2\Delta t)$ and $\tilde{\ddot{\mathbf{q}}}_w^{(l)} = (\tilde{\mathbf{q}}_w^{(l+1)} - 2\tilde{\mathbf{q}}_w^{(l)} + \tilde{\mathbf{q}}_w^{(l-1)})/\Delta t^2$, with one-sided differences at the window ends. Since the window is clamped at the last waypoint, the references become $\mathbf{q}_g$ at rest near the goal (final phase).}

\subsubsection{{Local trajectory optimization}}
The reference state at node $k$ is $\mathbf{x}_r^{(k)} \in \mathbb{R}^{3n}$, and the control input is the joint jerk $\mathbf{j}^{(k)} \in \mathbb{R}^n$. Given {the} waypoint references {$\tilde{\mathbf{x}}_w^{(k)} = [\tilde{\mathbf{q}}_w^{(k)\top}, \tilde{\dot{\mathbf{q}}}_w^{(k)\top}, \tilde{\ddot{\mathbf{q}}}_w^{(k)\top}]^\top$}, we formulate the following trajectory optimization (TO) problem over $N$ steps
\begin{subequations}\label{eq:mpc_compact}
\begin{align}
\min_{\{\mathbf{x}_r^{(k)},\,\mathbf{j}^{(k)}\}} \;\;
& \sum_{k=0}^{N} \Big(
\|\mathbf{x}_r^{(k)} - {\tilde{\mathbf{x}}_w^{(k)}}\|_{\mathbf{W}}^2
+ \|\mathbf{j}^{(k)}\|_{\mathbf{W}_j}^2
\Big) \label{eq:mpc_compact_obj} \\
\text{s.t.}\quad
& \mathbf{x}_r^{(k+1)} = \mathbf{f}(\mathbf{x}_r^{(k)}, \mathbf{j}^{(k)}, \mathbf{j}^{(k+1)}), \label{eq:mpc_compact_dyn} \\
& \mathbf{x}_r^{(0)} = \mathbf{x}_{r,\mathrm{init}}, \quad
\mathbf{j}^{(0)} = \mathbf{j}_{r,\mathrm{init}}, \quad
\mathbf{j}^{(N)} = \mathbf{0}, \label{eq:mpc_compact_init} \\
& \mathbf{x}_r^{(N)} \in \mathcal{X}_{\mathrm{term}}, \quad \mathbf{x}_r^{(k)} \in \mathcal{X}, \quad
\mathbf{j}^{(k)} \in \mathcal{J}, \label{eq:mpc_compact_bounds} \\
& {|\boldsymbol{\tau}(\mathbf{x}_r^{(k)})| \leq \boldsymbol{\tau}_{\max} - \boldsymbol{\delta}_\tau,} \label{eq:mpc_compact_tau}
\end{align}
\end{subequations}
where $\boldsymbol{\tau}(\mathbf{x}_r^{(k)}) = \mathbf{M}(\mathbf{q}_r^{(k)})\ddot{\mathbf{q}}_r^{(k)} + \mathbf{C}(\mathbf{q}_r^{(k)}, \dot{\mathbf{q}}_r^{(k)})\dot{\mathbf{q}}_r^{(k)} + \mathbf{G}(\mathbf{q}_r^{(k)}) + \mathbf{D}(\dot{\mathbf{q}}_r^{(k)})$ is the inverse dynamics.

{\emph{Cost and sets.} $\mathbf{W} = \mathrm{blkdiag}(w_q\mathbf{I}, w_v\mathbf{I}, w_a\mathbf{I})$ and $\mathbf{W}_j = w_j\mathbf{I}$, with units $\mathrm{rad}^{-2}$, $\mathrm{s}^{2}\mathrm{rad}^{-2}$, $\mathrm{s}^{4}\mathrm{rad}^{-2}$, and $\mathrm{s}^{6}\mathrm{rad}^{-2}$, so every term of \eqref{eq:mpc_compact_obj} is dimensionless (values in Table~\ref{tab:params}). The sets are boxes, $\mathcal{X} = \{\mathbf{x}: \mathbf{q}_{\min}+\boldsymbol{\delta}_q \leq \mathbf{q} \leq \mathbf{q}_{\max}-\boldsymbol{\delta}_q,\ |\dot{\mathbf{q}}| \leq \mathbf{v},\ |\ddot{\mathbf{q}}| \leq \mathbf{a}\}$ and $\mathcal{J} = \{|\mathbf{j}| \leq \mathbf{j}_{\max}\}$, with $\mathbf{v}$, $\mathbf{a}$, $\boldsymbol{\delta}_q$ from Proposition~\ref{prop:intersample}. Before the final phase, $\mathcal{X}_{\mathrm{term}} = \{\mathbf{x}: |\mathbf{x} - \tilde{\mathbf{x}}_w^{(N)}| \leq \boldsymbol{\epsilon}_{\mathrm{term}}\}$; in the final phase, $\mathcal{X}_{\mathrm{term}} = \{\mathbf{x}: |\mathbf{q} - \mathbf{q}_g| \leq \boldsymbol{\epsilon}_q,\ \dot{\mathbf{q}} = \ddot{\mathbf{q}} = \mathbf{0}\}$ is a set of rest states. The initial state $\mathbf{x}_{r,\mathrm{init}}$ is the reference of the previous solution at the current time, not the measured state, so the reference stays continuous; $\mathbf{j}_{r,\mathrm{init}}$ is the second jerk of the previous solution.}

{\emph{Exact discretization.} For the hat-basis jerk \eqref{eqn:jerk_input}, the jerk is linear on each interval, and exact integration of the triple integrator gives the affine map}
\begin{equation}\label{eq:trapz}
{\mathbf{x}_r^{(k+1)} = \mathbf{A}_d\mathbf{x}_r^{(k)} + \mathbf{B}_0\mathbf{j}^{(k)} + \mathbf{B}_1\mathbf{j}^{(k+1)},}
\end{equation}
{with $\mathbf{A}_d = \left[\begin{smallmatrix} 1 & \Delta t & \Delta t^2/2 \\ 0 & 1 & \Delta t \\ 0 & 0 & 1\end{smallmatrix}\right] \otimes \mathbf{I}_n$, $\mathbf{B}_0 = [\tfrac{\Delta t^3}{8}, \tfrac{\Delta t^2}{3}, \tfrac{\Delta t}{2}]^\top \otimes \mathbf{I}_n$, and $\mathbf{B}_1 = [\tfrac{\Delta t^3}{24}, \tfrac{\Delta t^2}{6}, \tfrac{\Delta t}{2}]^\top \otimes \mathbf{I}_n$, which defines $\mathbf{f}$. The nodes of \eqref{eq:trapz} coincide with the trajectory reconstructed by \eqref{eqn:jerk}, so the constraints act on the executed reference.}

Eq.~\eqref{eq:trapz} is the map used in our implementation. 
\rev{Its acceleration row coincides with the trapezoidal 
rule~\cite{iserles2009first}; however, the trapezoidal 
updates for velocity and position differ from (6) 
by $\Delta t^2(j^{(k+1)}-j^{(k)})/12$ and 
$\Delta t^3j^{(k+1)}/12$ per step, respectively.}

\begin{proposition}[Inter-sample bounds]\label{prop:intersample}
{If $|\dot{q}_r^{(k)}| \leq v$, $|\ddot{q}_r^{(k)}| \leq a$, and $|j^{(k)}| \leq j_{\max}$ at all nodes of one joint, then for all $t \in [t_k, t_{k+1}]$: $|\ddot{q}_r(t)| \leq a + j_{\max}\Delta t/4$, $|\dot{q}_r(t)| \leq v + a\Delta t/2 + j_{\max}\Delta t^2/8$, and $q_r(t)$ differs from the nearer node by at most $\delta_q = v\Delta t/2 + a\Delta t^2/8 + j_{\max}\Delta t^3/48$.}
\end{proposition}
{The proof (supplementary material) uses $|\dddot{q}_r(t)| \leq j_{\max}$, the deviation of the acceleration from its chord, and Taylor expansions around the nearer node. Given the actuator limits $\bar{\mathbf{v}}$, $\bar{\mathbf{a}}$, we set $\mathbf{a} = \bar{\mathbf{a}} - \mathbf{j}_{\max}\Delta t/4$ and $\mathbf{v} = \bar{\mathbf{v}} - \mathbf{a}\Delta t/2 - \mathbf{j}_{\max}\Delta t^2/8$, and shrink the position box by $\boldsymbol{\delta}_q$, so the continuous reference satisfies all joint limits.}

{\emph{Torque margin.} The CTC command \eqref{eq:ctc} is $\boldsymbol{\tau}_{\mathrm{cmd}} = \boldsymbol{\tau}(\mathbf{x}_r) + \Delta\boldsymbol{\tau}$, where $\Delta\boldsymbol{\tau}$ collects the feedback $-\mathbf{M}(\mathbf{q})(\mathbf{K}_1\mathbf{e} + \mathbf{K}_2\dot{\mathbf{e}})$ and the difference of the model terms evaluated at the measured and the reference state. Constraint \eqref{eq:mpc_compact_tau} alone therefore does not bound the command. For $\|\mathbf{e}\|_\infty \leq \bar{e}$ and $\|\dot{\mathbf{e}}\|_\infty \leq \bar{e}_v$, $\|\Delta\boldsymbol{\tau}\|_\infty \leq \bar{m}(k_1\bar{e} + k_2\bar{e}_v) + L_{\mathrm{id}}(\bar{e} + \bar{e}_v)$, with $\bar{m}$ bounding $\|\mathbf{M}\|_\infty$, $k_1, k_2$ the largest gains, and $L_{\mathrm{id}}$ a Lipschitz constant of the inverse dynamics; $L_{\mathrm{id}}$ times the state variation of Proposition~\ref{prop:intersample} also bounds the change of $\boldsymbol{\tau}(\mathbf{x}_r(t))$ between nodes (derivation in the supplementary material). This constraint therefore also bounds the command if $\delta_\tau$ covers both terms for the tracking errors that occur. The torque limits are thus enforced on the reference with a margin; the bound on the command depends on $\bar{e}$ and $\bar{e}_v$ and is not verified experimentally in this work.}

{\emph{Solver.} Problem \eqref{eq:mpc_compact} is formulated in CasADi
\cite{andersson2018casadi} and solved with IPOPT \cite{wachter2006implementation},
warm-started with the previous solution shifted by one step. Only
\eqref{eq:mpc_compact_tau} is nonlinear. Each solve is limited by an iteration cap
and a wall-time budget that leaves room within $\Delta t$ for the collision check.
If IPOPT does not converge within these limits, the shifted previous solution,
extended by zero jerk, is applied. After $n_f < N$ consecutive failures, so that
the shifted solution is still defined, the robot brakes (Section~\ref{sec:algo}).}

\begin{figure}
    \centering
    \includegraphics[width=0.8\linewidth]{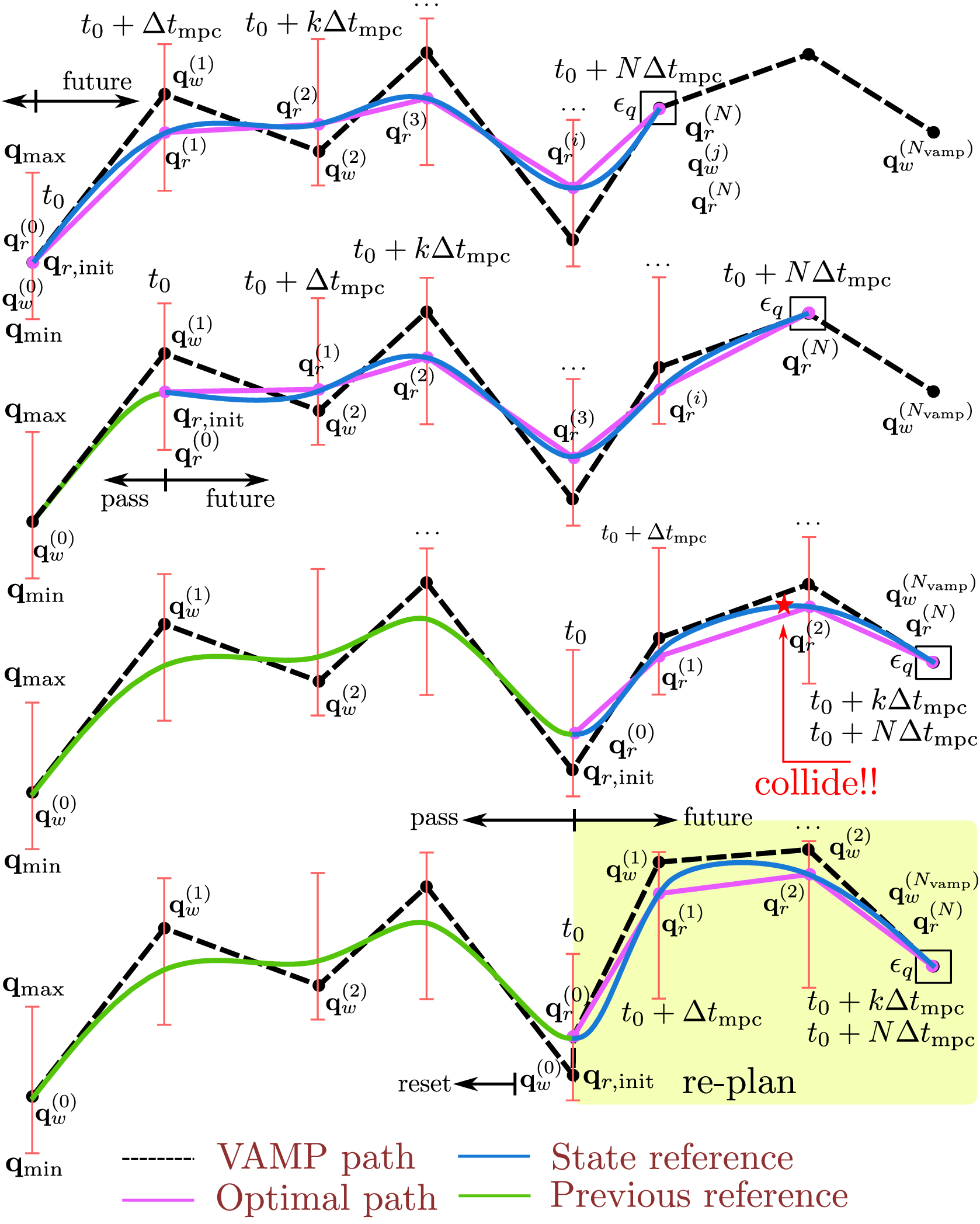}
    \caption{Overview of the CASTOR framework. The VAMP path (black dashed) provides waypoints, while the TO generates a smooth trajectory (magenta) tracked by the system (blue). The previous reference is shown in green. Waypoint stride may cause deviations and potential collisions (red star), which trigger replanning from the current state to generate a new feasible trajectory (yellow region).}
    \label{fig:camping}
\end{figure}

\subsubsection{Waypoint Stride {as Time Scaling}}
{Per TO step of length $\Delta t$, the window advances by $\sigma$ waypoints, i.e., by $\sigma\Delta t_w$ of nominal path time. The stride is therefore a time scaling with factor $\kappa = \sigma\Delta t_w/\Delta t$; with $\Delta t_w = 25$\,ms and $\Delta t = 50$\,ms, $\sigma = 2$ gives the nominal timing $\kappa = 1$. The TO has $N+1$ nodes for any $\sigma$, so the stride does not shrink each solve; it reduces the number of control steps, and hence the total computation and the completion time, needed to traverse a path. For large $\kappa$, the joint and torque limits keep the TO from following the widely spaced waypoints, so the trajectory cuts corners, deviates more from the collision-free path, and triggers more replans (Section~V).}

\subsubsection{{Collision Check and Replanning}}\label{sec:collision}
{Collision avoidance is not a constraint of \eqref{eq:mpc_compact}; CASTOR uses a collision-check-and-replan mechanism rather than collision-constrained trajectory optimization.} After each solve, the reference is reconstructed via \eqref{eqn:jerk}, and the robot body is approximated by $m$ spheres $\mathbb{B}(\mathbf{c}_k(\mathbf{q}), \rho_k)$. Given the obstacle point cloud $\mathcal{O} = \{\mathbf{o}_j\}_{j=1}^{N_o}$, CAPT evaluates the predicate
\begin{equation}\label{eqn:collision_pred}
\mathrm{Col}(\mathbf{q}, \mathcal{O}) =
\begin{cases}
1, & \exists\, k,\, j \ \text{s.t.}\ \|\mathbf{c}_k(\mathbf{q}) - \mathbf{o}_j\| \le \rho_k {+ \Delta\rho_k}, \\
0, & \text{otherwise},
\end{cases}
\end{equation}
{by a $k$-d tree descent whose depth grows logarithmically with $N_o$ \cite{ramsey2024collision}.} The reference is sampled at instants $\{t_i\}$ {with spacing $\delta t$ over the horizon}, and a collision is declared if $\mathrm{Col}(\mathbf{q}_r(t_i), \mathcal{O}) = 1$ for any $t_i$.

{\emph{Inflation.} For a revolute chain, $\|\partial\mathbf{c}_k/\partial q_l\|$ is the distance from $\mathbf{c}_k$ to the axis of joint $l$, bounded by the sum $\bar{r}_{lk}$ of the link lengths between them. Hence $L_k = (\sum_l \bar{r}_{lk}^2)^{1/2}$ bounds the Jacobian of $\mathbf{c}_k$ for all configurations, and $\|\mathbf{c}_k(\mathbf{q}) - \mathbf{c}_k(\mathbf{q}')\| \leq L_k\|\mathbf{q} - \mathbf{q}'\|$; $L_k$ is computed offline. By Proposition~\ref{prop:intersample}, the reference joint speeds are bounded by $\bar{v}$. We set $\Delta\rho_k = \sqrt{n}L_k(\bar{v}\delta t/2 + \bar{e}) + v_oT_{\mathrm{lat}}$, where $\bar{e}$ bounds the joint tracking error, $v_o$ is an assumed obstacle speed bound, and $T_{\mathrm{lat}}$ is the latency from sensing to command.}

\begin{proposition}[Sampled check]\label{prop:collision}
{If $\mathrm{Col}(\mathbf{q}_r(t_i), \mathcal{O}) = 0$ for all samples, then for every $t$ in the horizon, the spheres of any configuration $\mathbf{q}$ with $\|\mathbf{q} - \mathbf{q}_r(t)\|_\infty \leq \bar{e}$ contain no point of $\mathcal{O}$.}
\end{proposition}
{The proof follows from the triangle inequality with the nearest sample (supplementary material). The result holds with respect to the cloud $\mathcal{O}$ and assumes that it represents the obstacle surfaces densely and that obstacles move by at most $v_oT_{\mathrm{lat}}$ before the check. Each step re-checks the trajectory against the latest cloud, but the margin does not cover obstacle motion over the whole horizon; for continuously moving obstacles, CASTOR is reactive without a formal guarantee and is evaluated empirically in Section~V.}

When a collision is detected, the global planner is re-invoked from the current robot state. The replanning process is triggered only upon collision detection. Different random seeds are used at each replanning step to prevent convergence to identical infeasible paths, thereby avoiding cyclic replanning.

\subsection{Algorithm overview}\label{sec:algo}

\begin{algorithm}[t]
\caption{The CASTOR control loop}
\label{alg:camping}
\begin{algorithmic}[1]
\Require $\mathcal{T}$: task queue, $\sigma$: waypoint stride, $N$: TO horizon
\Ensure $\mathbf{j}$: jerk command applied at each control step
\Function{Plan}{$\mathcal{T},\sigma,N$}
  \State $\texttt{newGoal}\gets\textsc{True}$, $\texttt{replan}\gets\textsc{False}$, $i\gets0$
  \While{$\mathcal{T}\neq\varnothing$}
    \State $(\mathcal{O},\mathbf{q},{\dot{\mathbf{q}}},\mathbf{x}_r)\gets\Call{Sense}{}$ \Comment{cloud, meas.\ \& ref.\ state}
    \If{$\texttt{newGoal}$}
      \State $\mathbf{q}_g\gets\Call{IK}{\mathcal{T}.\textsc{front},\mathcal{O},\mathbf{q}}$ \Comment{collision-aware IK}
    \EndIf
    \If{$(\texttt{newGoal}\lor\texttt{replan})$ {$\land\ \lnot\Call{VampBusy}{}$}}
      \State {$\Call{VampAsync}{\mathbf{q},\mathbf{q}_g,\mathcal{O},\textit{seed}}$} \Comment{{own thread}}
    \EndIf
    \If{{$\Call{VampDone}{}$}}
      \State {$\mathcal{Q}\gets\Call{VampResult}{}$}; $i\gets0$; $\texttt{newGoal},\texttt{replan}\gets\textsc{False}$
    \EndIf
    \If{{$\texttt{replan}$}}
      \State {$\mathbf{J}\gets\Call{Brake}{\mathbf{x}_r}$} \Comment{{jerk-limited stop}}
    \Else
      \State $\mathbf{R}\gets\{\mathcal{Q}_{\min(i+k\sigma,\,|\mathcal{Q}|-1)}\}_{k=0}^{N}$
      \State $\mathbf{J}\gets\Call{SolveTO}{\mathbf{R},\mathbf{x}_r}$ \Comment{Eq.~\eqref{eq:mpc_compact}}
      \If{$\Call{InCollision}{\mathbf{J},\mathbf{x}_r,\mathcal{O}}$} \Comment{Eq.~\eqref{eqn:collision_pred}}
        \State $\texttt{replan}\gets\textsc{True}$; {$\mathbf{J}\gets\Call{Brake}{\mathbf{x}_r}$}
      \Else
        \State $i\gets i+\sigma$
      \EndIf
    \EndIf
    \State $\Call{Apply}{\mathbf{J}[0]}$
    \If{{$\|\mathbf{q}-\mathbf{q}_g\|_\infty<\epsilon_q \land \|\dot{\mathbf{q}}\|_\infty<\epsilon_v \land e_p(\mathbf{q})<\epsilon_p$}}
      \State $\mathcal{T}.\Call{pop}{}$; $\texttt{newGoal}\gets(\mathcal{T}\neq\varnothing)$
    \EndIf
  \EndWhile
\EndFunction
\end{algorithmic}
\end{algorithm}

Algorithm~\ref{alg:camping} summarizes the pipeline. VAMP is called only when the goal changes or the collision check flags the predicted trajectory, {and it runs in a separate thread, so a slow global query never blocks the control loop.} The TO tracks the strided window in a receding-horizon manner {and returns a smooth, constraint-satisfying jerk sequence.}

{\emph{Braking during replanning.} The previous reference may be unsafe after the environment changes, so it is not tracked while VAMP replans. \textsc{Brake} solves \eqref{eq:mpc_compact} with the current position held as reference and the rest set as terminal set; so every feasible braking plan reaches rest within one horizon $N\Delta t$. The braking trajectory is also checked; if it is flagged, for example because an obstacle moves toward the robot, it is still executed, as stopping is the least harmful action available to the planner. The TO restarts from the braking reference, which keeps the reference $\mathcal{C}^2$.}

{\emph{Task completion.} A task is completed when the measured joint error, the joint speed, and the end-effector position error $e_p(\mathbf{q})$ are below their tolerances. \rev{Jerk magnitude alone is not a reliable indicator of task completion, as it can remain small away from the goal.}

{\emph{Properties and limitations.} In the final phase, the window is the goal at rest and $\mathcal{X}_{\mathrm{term}}$ is a rest set; since $\mathbf{x}_{r,\mathrm{init}}$ comes from the previous reference, the previous solution shifted by one step and extended with zero jerk is feasible, so the TO is recursively feasible in this phase. Without replanning, $i$ grows by $\sigma$ per step, so the final phase is reached in finitely many steps. We do not claim recursive feasibility before the final phase, convergence under repeated replans, or collision avoidance for moving obstacles; Section~V-G reports collisions even for obstacle speeds up to $v_o$.}

\section{Experimental Results}
\begin{figure*}
    \centering
    \includegraphics[width=0.85\linewidth]{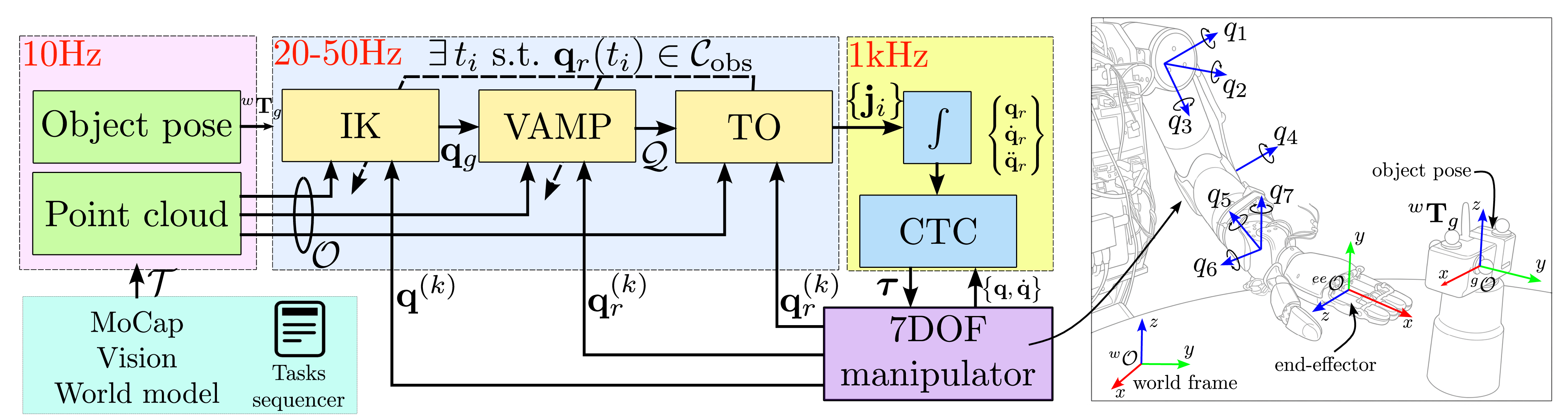}
    \caption{System architecture of CASTOR (left) and the experimental robot model and coordinate frames (right).}
    \label{fig:camping-structure}
\end{figure*}

\subsection{Laboratory Setup}
We evaluate CASTOR on a 7-DoF robot arm with the hierarchical structure of Fig.~\ref{fig:camping-structure}: an inner CTC loop tracks the {reference reconstructed from the} TO jerk commands, and an outer loop updates perception (motion capture and/or vision), the world model, and the task-level planning. At the low level, the torque controller runs on a Linux device with a real-time kernel and communicates with the EtherCAT slave motor drivers via the IgH EtherCAT master at \SI{1}{\kilo\hertz}. For the VAMP/CAPT representation of the robot, the manipulator and its supporting body are approximated using a set of 51 spheres. For the TO problem, the prediction horizon is set to $N = 20$ with a sampling time of {$\Delta t$} $= \SI{50}{\milli\second}$ (\SI{20}{\hertz}). {The VAMP path is discretized at a \SI{25}{\milli\second} {nominal} resolution with stride $\sigma = 2$.} \rev{For global planning, VAMP employs the RRT-Connect planner with a 1.0 rad extension range and Halton sampling. The resulting path is shortcut and B-spline smoothed, then interpolated before being passed to the TO.}

{\emph{Synchronization.} Perception (MoCap poses and point cloud) updates at \SI{10}{\hertz}, the TO and collision check at \SI{20}{\hertz}, and the CTC at \SI{1}{\kilo\hertz}, interpolating the latest TO solution with \eqref{eqn:jerk}. Each module reads the latest output of the module above it (zero-order hold), and VAMP runs in its own thread. Table~\ref{tab:params} lists the parameters of the implementation used in Section~V-G, including the latency $T_{\mathrm{lat}}$ from a point-cloud update to the first command that uses it.}

\begin{table}[t]
\centering
\caption{Implementation parameters. Joint order: shoulder 
pitch/roll/yaw, elbow, and wrist yaw/roll/pitch. 
The notation $(\times n)$ denotes $n$ repeated entries.}
\label{tab:params}
\scriptsize
\setlength{\tabcolsep}{3pt}
\renewcommand{\arraystretch}{1.15}

\begin{tabularx}{\columnwidth}{
    @{}l>{\raggedright\arraybackslash}X
       l>{\raggedright\arraybackslash}X@{}}
\toprule
\textbf{Parameter} & \textbf{Value}
& \textbf{Parameter} & \textbf{Value} \\
\midrule

\multicolumn{4}{@{}l}{\textit{Trajectory optimization}} \\
\addlinespace[2pt]

$w_q,w_v,w_a,w_j$
& $10^4,100,1,0.01$
& $j_{\max}$ [rad/s$^3$]
& $100$ \\

$\bar{v}$ [rad/s]
& $2.0\,(\times4)$, $2.5\,(\times3)$
& $v$ [rad/s]
& $1.5\,(\times4)$, $1.75\,(\times3)$ \\

$\bar{a}$ [rad/s$^2$]
& $20\,(\times4)$, $30\,(\times3)$
& $a$ [rad/s$^2$]
& $18.75\,(\times4)$, $28.75\,(\times3)$ \\

$\tau_{\max}$ [Nm]
& $66\,(\times4)$, $34$, $11\,(\times2)$
& $\delta_\tau$ [Nm]
& $26.7,26.9,14.3,$ $16.2,3.8,2.4,1.6$ \\

\midrule
\multicolumn{4}{@{}l}{\textit{Control and tracking}} \\
\addlinespace[2pt]

$K_1$ [s$^{-2}$]
& $900\,(\times4)$, $3600$,
  $4{\cdot}10^4\,(\times2)$
& $K_2$ [s$^{-1}$]
& $60\,(\times4)$, $120$, $400\,(\times2)$ \\

$\epsilon_q,\epsilon_v,\epsilon_p$
& $0.02$ rad, $0.05$ rad/s, $0.01$ m
& $\bar{e}$ [mrad]
& $4.6,4.3,7.0,6.7,$ $0.8,13.9,6.2$ \\

\midrule
\multicolumn{4}{@{}l}{
    \textit{Collision checking and computation}} \\
\addlinespace[2pt]

$\delta_q$ [rad]
& $0.044\,(\times4)$, $0.053\,(\times3)$
& $\delta t$ [ms]
& $5$ \\

$v_o$ [m/s]
& $0$ / $0.3$
& $\Delta\rho_{\max}$ [mm]
& $26$ / $63$ \\

IPOPT
& $50$ iter., $40$ ms
& $T_{\mathrm{lat}}$ [ms]
& $62$ / $113$ \\

\bottomrule
\end{tabularx}

\vspace{2pt}
\parbox{\columnwidth}{\scriptsize
For $v_o$ and $\Delta\rho_{\max}$, values correspond to
static and moving obstacles, respectively.
For $T_{\mathrm{lat}}$, values denote the mean and maximum.}
\end{table}

\subsection{Baseline Comparison}
\label{sec:baseline}

{CASTOR is compared against three baselines on 10 scenes with 20 randomized start-goal queries each: (i) cuRobo~\cite{sundaralingam2023curobo}, a GPU-accelerated global motion generator operating on a signed distance field built from the same point cloud; (ii) VAMP~\cite{thomason2024motions} followed by TOPPRA~\cite{pham2018new}; and (iii) VAMP followed by the jerk-limited online parameterization Ruckig~\cite{berscheid2021jerk}. All methods share the same 51-sphere robot geometry, joint limits, and, where applicable, identical velocity, acceleration, and jerk bounds. Experiments are executed on {a laptop with an} Intel Core Ultra 9 275HX {CPU} and {an} NVIDIA GeForce RTX 5060 Laptop GPU.}

{\emph{Timing and hardware.} TTFC is the time each method takes to produce its first executable command; perception latency is not included. cuRobo runs on the GPU and the other methods on the CPU of the same laptop, so the cuRobo times depend on the GPU and would likely be lower on a desktop GPU, whereas CASTOR requires no GPU, which matters for the embedded computer of a humanoid.}

{{Table~\ref{tab:baseline} reports success rate, time to first command, maximum executed jerk, and joint-space path length. Tracking error is not compared, since all methods use the same CTC.} CASTOR attains 100\% success with a time to first command of 6.45\,ms. {Among the CPU-based methods, VAMP+Ruckig also bounds the jerk and is faster to the first command, but it parameterizes a fixed path without torque limits and cannot replan during execution.} VAMP+TOPPRA yields jerk-unbounded trajectories, and cuRobo requires GPU hardware and SDF construction.}

\begin{table}[t]
\centering
\caption{Baseline comparison over 200 planning queries (mean $\pm$ std over successful queries). TTFC: time to first command.}
\label{tab:baseline}
\setlength{\tabcolsep}{4pt}
\renewcommand{\arraystretch}{1.15}
\begin{tabular}{l cccc}
\toprule
Method & \makecell{Success\\{[\%]}} & \makecell{TTFC\\{[ms]}} & \makecell{Max jerk\\{[rad/s$^3$]}} & \makecell{Path len.\\{[rad]}} \\
\midrule
cuRobo\,\cite{sundaralingam2023curobo} (GPU) & 100.0 & 164.76\,$\pm$\,51.17 & 85       & 3.80 \\
VAMP\,+\,TOPPRA\,\cite{pham2018new}         & 100.0 & 4.19\,$\pm$\,1.14   & $\infty$ & 4.06 \\
VAMP\,+\,Ruckig\,\cite{berscheid2021jerk}    & 99.0  & 0.18\,$\pm$\,0.15   & 100      & 4.05 \\
\textbf{CASTOR (ours)}                        & {100.0} & 6.45\,$\pm$\,1.18 & 100      & 4.05 \\
\bottomrule
\end{tabular}
\end{table}

\subsection{Waypoint Stride Ablation}
\label{sec:ablation}

{The stride factor $\sigma$ mediates the trade-off between {completion time} and fidelity to the global path. Table~\ref{tab:stride} sweeps $\sigma \in \{1, 2, 3, 4\}$ on a randomized scene over 20 seeds per setting. Increasing $\sigma$ reduces the {completion} time from 14.03\,{s} to 5.79\,{s} but increases the RMS path deviation and the number of collision-triggered replans.} {The TO time per solve grows with $\sigma$, because the horizon length is fixed (Section~IV-A) while wider waypoint spacing activates more velocity, acceleration, and torque constraints. The completion time saturates for $\sigma \geq 3$, because the TO cannot follow references that advance faster than the joint limits allow.}

{\emph{Selection criterion.} We choose the largest stride whose time scaling does not exceed the nominal path timing, $\kappa = \sigma\Delta t_w/\Delta t \leq 1$, which gives $\sigma = 2$. Relative to $\sigma = 2$, the faster settings $\sigma = 3$ and $4$ shorten the completion time by 22\% and 24\%, but multiply the RMS deviation by 2.6 and 6.7 and increase the number of replans by 24\% and 58\%; each replan stops the robot, and the deviation erodes the clearance of the collision-free path.}

\begin{table}[t]
\centering
\caption{Effect of the waypoint stride $\sigma$}
\label{tab:stride}
\setlength{\tabcolsep}{2.5pt}
\renewcommand{\arraystretch}{1.2}
\begin{tabular*}{\linewidth}{@{\extracolsep{\fill}}ccccc@{}}
\toprule
$\sigma$ 
& \makecell{Traj. Opt. time\\{[ms]}} 
& \makecell{RMS deviation\\{[rad]}} 
& \makecell{Replans\\{[count]}} 
& \makecell{Completion time\\{[s]}} \\
\midrule
1 & 2.05 & 0.0068 & 4.1 & 14.03 \\
2 & 2.20 & 0.0175 & 8.6 & 7.64 \\
3 & 3.22 & 0.0457 & 10.7 & 5.96 \\
4 & 5.47 & 0.1167 & 13.6 & 5.79 \\
\bottomrule
\end{tabular*}
\end{table}

\subsection{Obstacle-Free Tracking}
\begin{figure}
    \centering
    \includegraphics[width=0.75\linewidth]{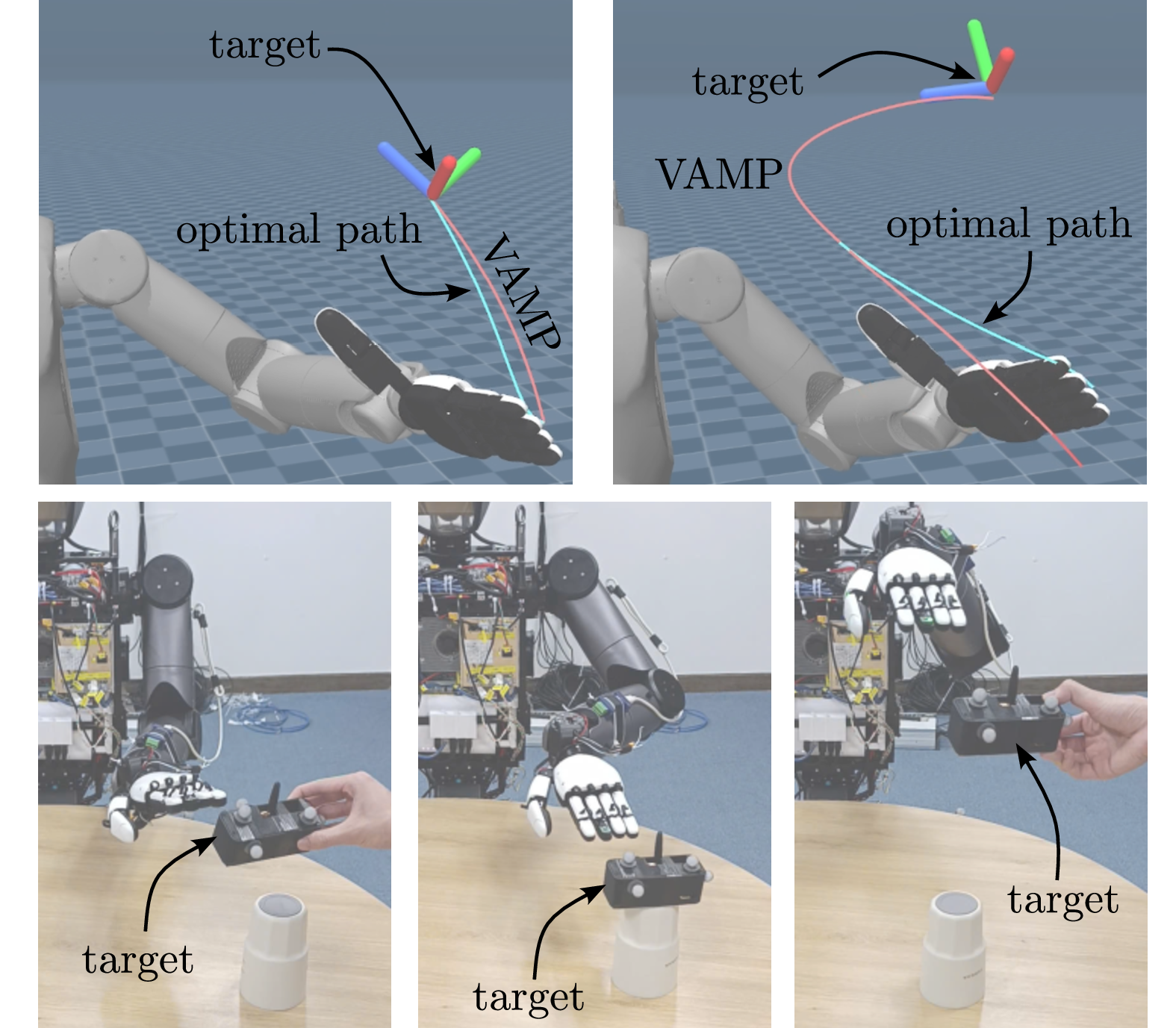}
    \caption{Online target updates in CASTOR. The $xyz$ axes denote the end-effector pose. In simulation (top), the red curve shows the VAMP path and the cyan curve the optimized trajectory. The bottom row presents the MoCap-based system with manually updated targets.}
    \label{fig:obstacle-free}
\end{figure}

In the first experiment, {as shown in Fig.~\ref{fig:obstacle-free}, the algorithm is validated in MuJoCo~\cite{todorov2012mujoco}, where the target pose is randomly updated every 0.5\,s, and on the real robot, where a motion capture (MoCap) system provides target updates at 10\,Hz. No point cloud is used in this experiment.}

The per-module computation times are shown in Fig.~\ref{fig:exectime} (red curve). {The VAMP planner averages \SI{0.216}{\milli\second} (over 13 target updates; worst case about \SI{0.68}{\milli\second}), and the TO solver takes about \SI{2.2}{\milli\second} per step (worst case \SI{8.4}{\milli\second}), well within the \SI{50}{\milli\second} period of the TO. The TO solve time does not depend on the cloud, which agrees with the comparable mean of \SI{2.16}{\milli\second} with about \num{20000} points in Section~\ref{sec:rack} (blue curve). Per horizon, the collision check performs one CAPT query for each robot sphere and sample; each query descends the tree to a depth that grows logarithmically with $N_o$ (Section~\ref{sec:collision}) and then tests the points stored at the reached leaf, whose number depends on the local point density.}

\subsection{Industrial Rack}\label{sec:rack}

\begin{figure}
    \centering
    \includegraphics[width=0.75\linewidth]{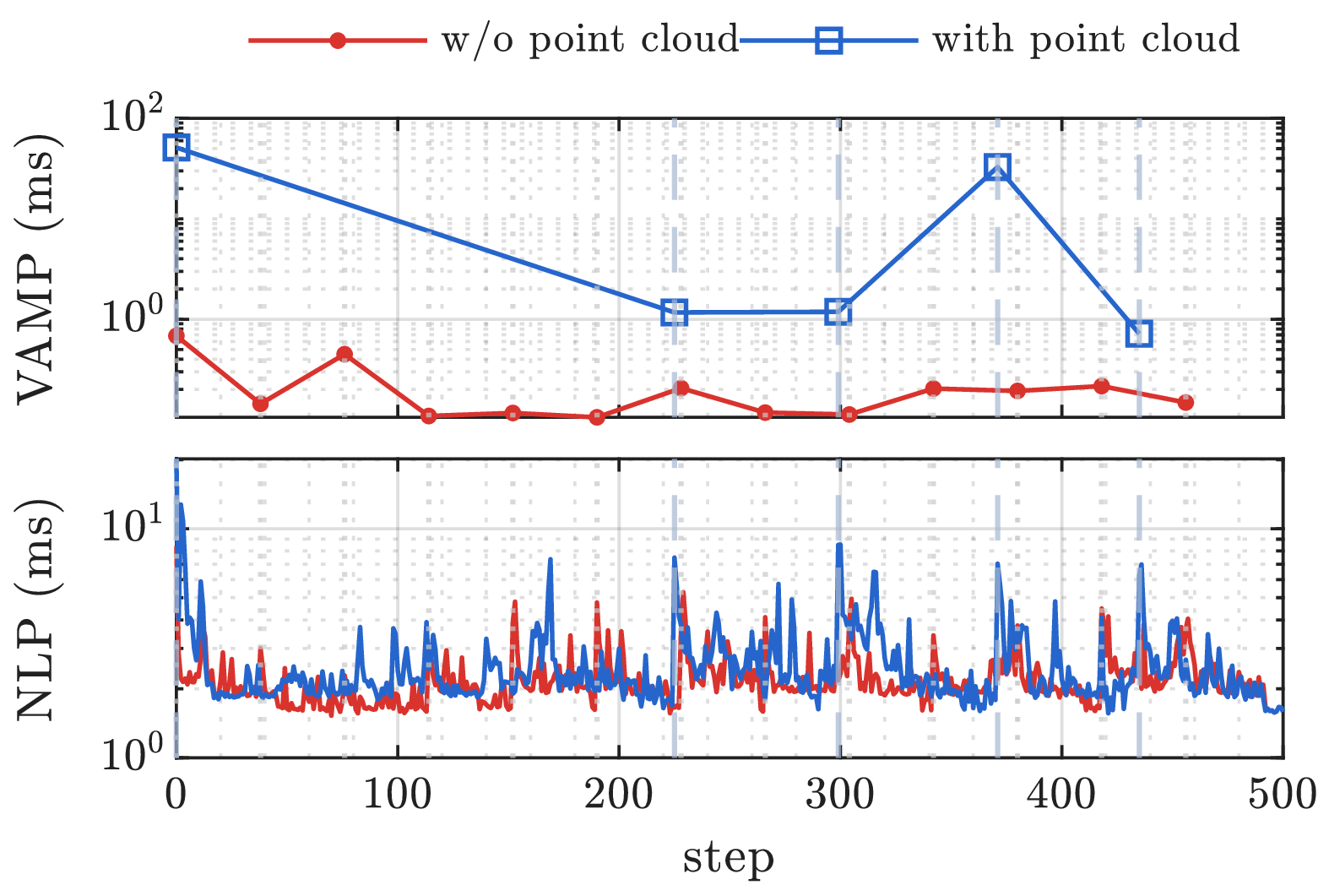}
    \caption{Wall time per control step for the CASTOR planning modules: VAMP (top) and TO (bottom). The vertical gray dashed lines indicate changes in the target pose, which trigger recomputation of the global path.}
    \label{fig:exectime}
\end{figure}

In the second experiment (Fig.~\ref{fig:kitting}), the robot reaches several grasp poses in a cluttered industrial rack from the home configuration and returns to rest.

\begin{figure}
    \centering
    \includegraphics[width=0.75\linewidth]{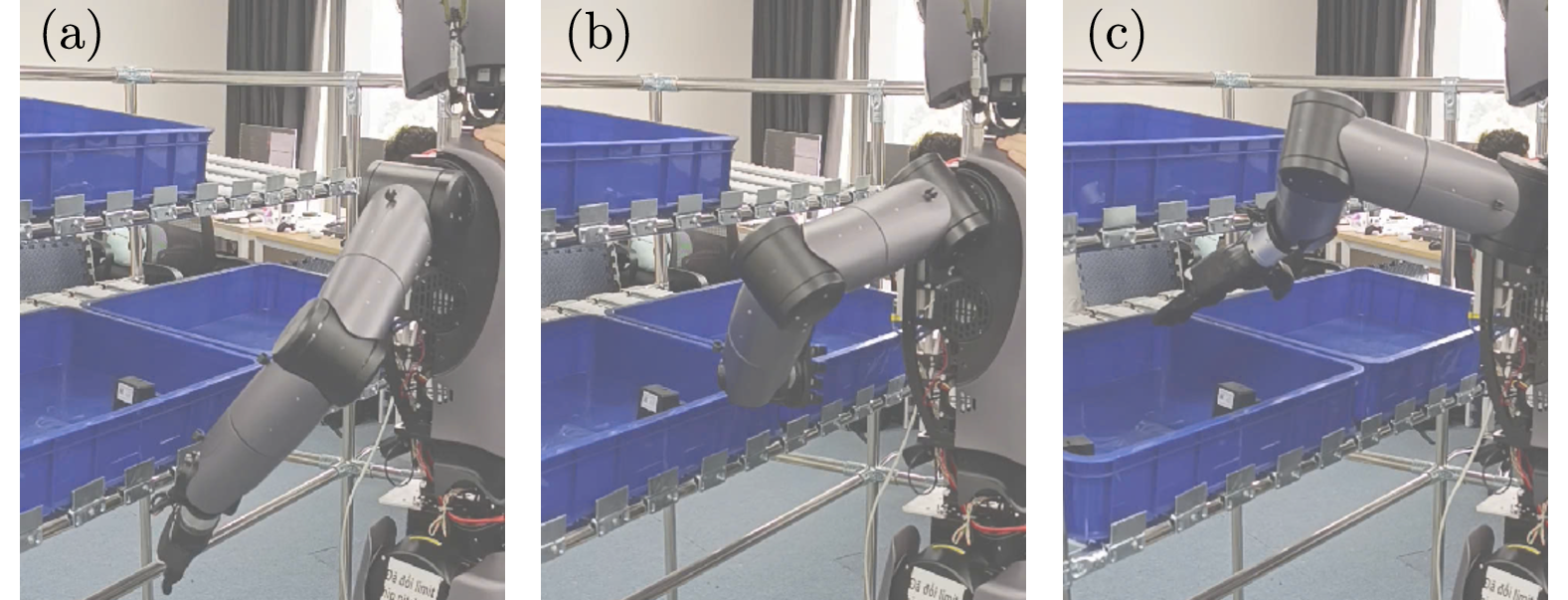}
    \caption{Illustration of motion planning in a dense industrial rack scenario with bins. (a) The robot moves from the home configuration. (b) Collision-free motion is generated while avoiding the rack and bins. (c) The robot reaches the target grasp pose.}
    \label{fig:kitting}
\end{figure}

\begin{figure}
    \centering
    \includegraphics[width=0.75\linewidth]{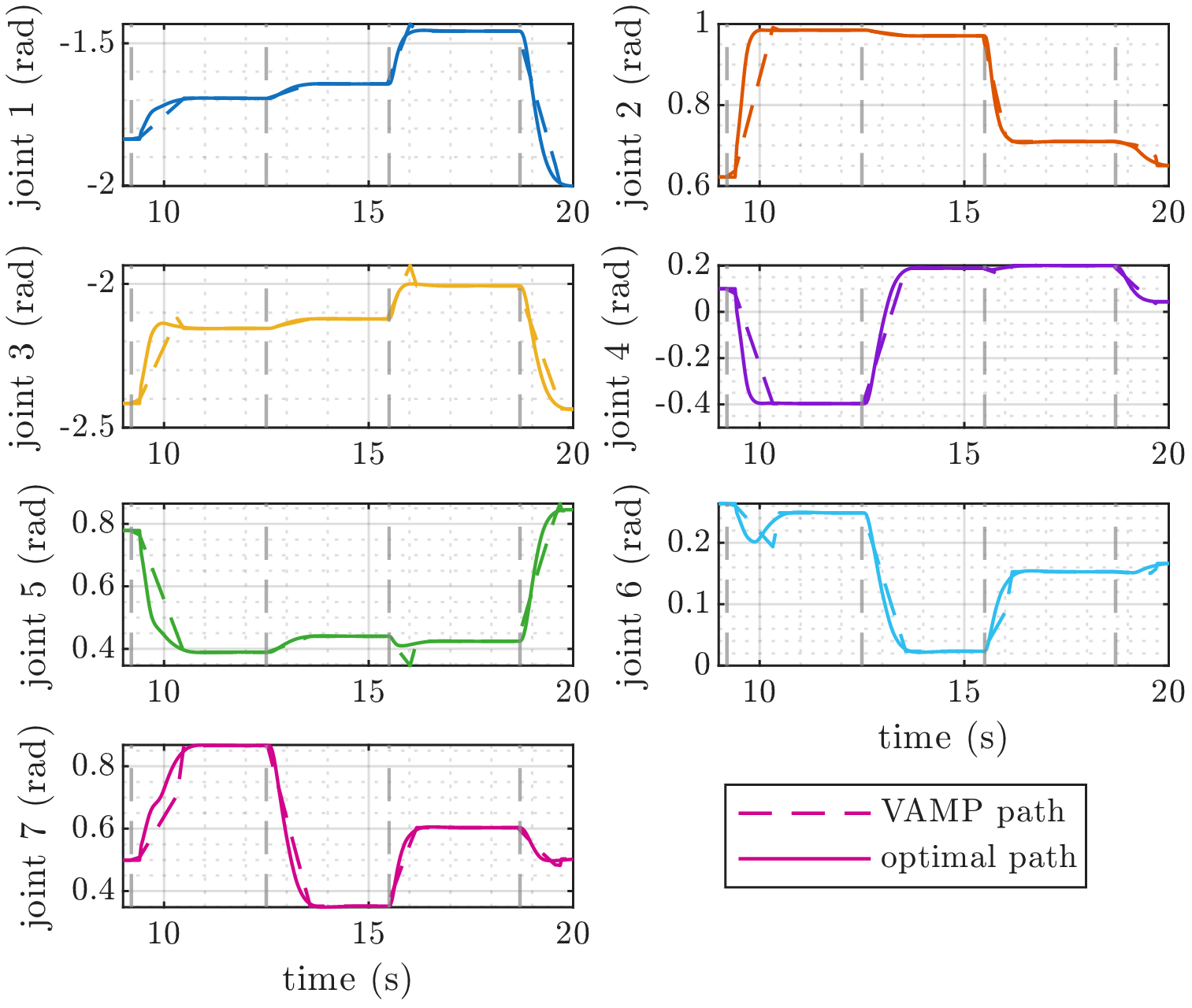}
    \caption{Performance evaluation of the TO. The dashed lines show the original VAMP path, the solid lines the optimized trajectory, and the vertical dashed lines indicate the triggers of global path recomputation.}
    \label{fig:state-kitting}
\end{figure}

The scene is represented by approximately \num{20000} points, and the TO solver maintains real-time performance (Fig.~\ref{fig:exectime}), staying around \SI{2.16}{\milli\second} per control cycle {(worst case 10\,ms)}. Owing to the increased scene complexity and waypoint count, the VAMP planner slows to \SI{98.2}{\milli\second} on average {(over 5 invocations; worst case 216\,ms)} for global path generation. {The braking fallback of Section~\ref{sec:algo} was not used in the hardware runs; while VAMP replanned, the CTC continued the previous reference. By Algorithm~\ref{alg:camping}, a replan starts at the TO step after the collision flag, and its path is used at the first TO step after VAMP returns, so the replanning latency is the VAMP query time reported above plus one to two TO periods (50 to 100\,ms), provided VAMP is idle when the collision is flagged. No contact with the rack occurred in these runs.}

Figs.~\ref{fig:state-kitting} and \ref{fig:jerk-kitting} show the state, the VAMP path, and the jerk input. In the zoomed interval between \SI{9}{\second} and \SI{20}{\second}, global replanning is triggered four times, at \SI{9.2}{\second}, \SI{12.5}{\second}, \SI{15.5}{\second}, and \SI{18.7}{\second}. After each replanning phase, {the optimized trajectory converges smoothly to the new VAMP path before tracking the next target. The resulting trajectories remain smooth, and the jerk inputs consistently satisfy the imposed saturation constraints}.

\begin{figure}
    \centering
    \includegraphics[width=0.75\linewidth]{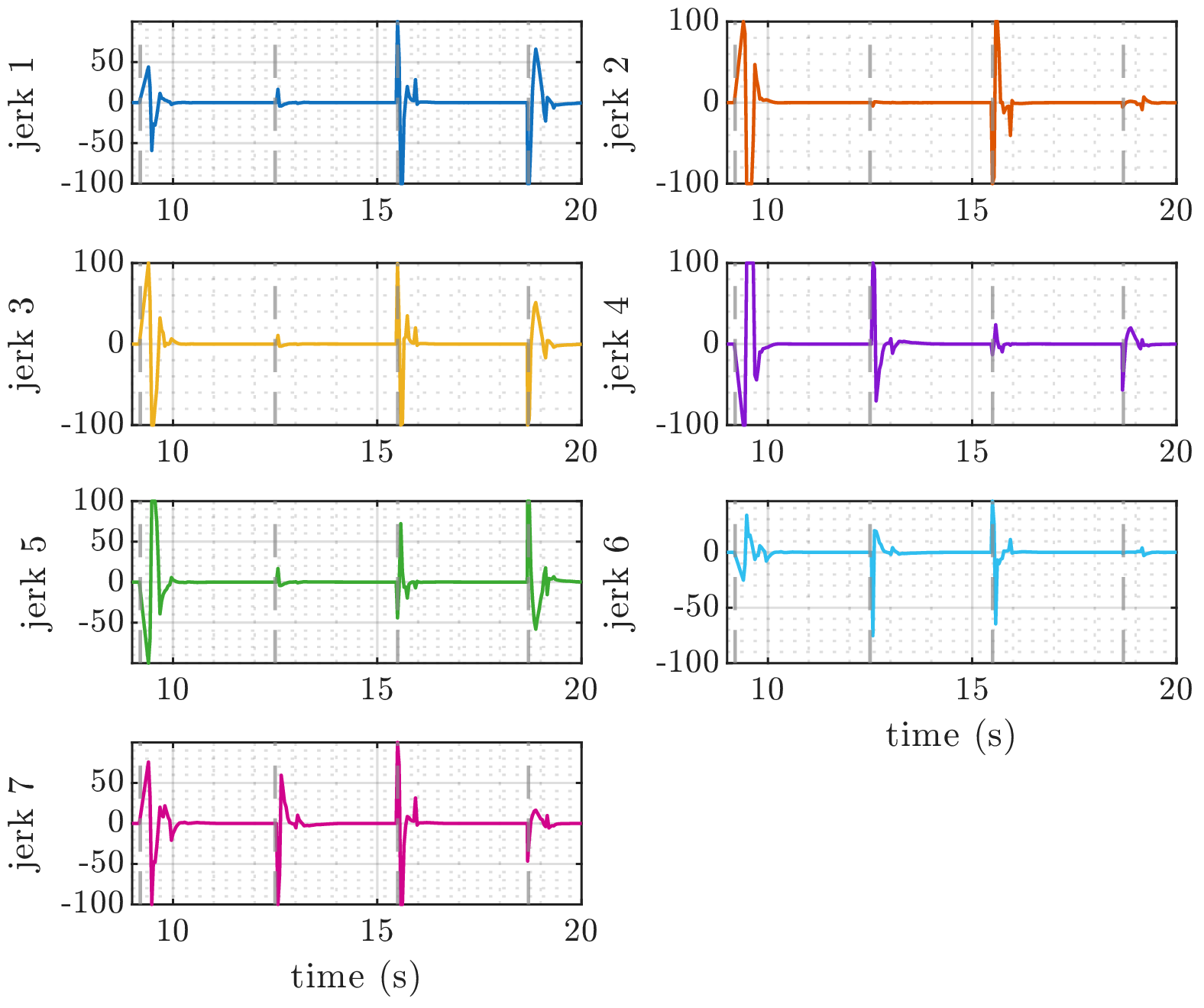}
    \caption{Evolution of the commanded jerk over time, remaining within the imposed saturation bounds.}
    \label{fig:jerk-kitting}
\end{figure}

\subsection{{Obstacles Added During Execution}}
In the third experiment (Fig.~\ref{fig:dynamic-obstacle}), the robot moves between two end-effector poses above a table. During execution, an obstacle is placed on the table across the current motion, and CASTOR replans; a second obstacle then blocks the updated path and triggers another replan. {The obstacles are static once placed, so this experiment tests the response to a sudden change of the environment rather than to continuous motion.}

Fig.~\ref{fig:ee_time} shows the resulting end-effector motion. {Since the collision check uses the latest cloud at every TO step, a new obstacle for which \eqref{eqn:collision_pred} holds along the predicted reference is flagged at the first TO step after the cloud update that contains it; the replanning latency after the flag is as in Section~\ref{sec:rack}. No contact with the obstacles occurred in these runs.}

\begin{figure}
    \centering
    \includegraphics[width=0.75\linewidth]{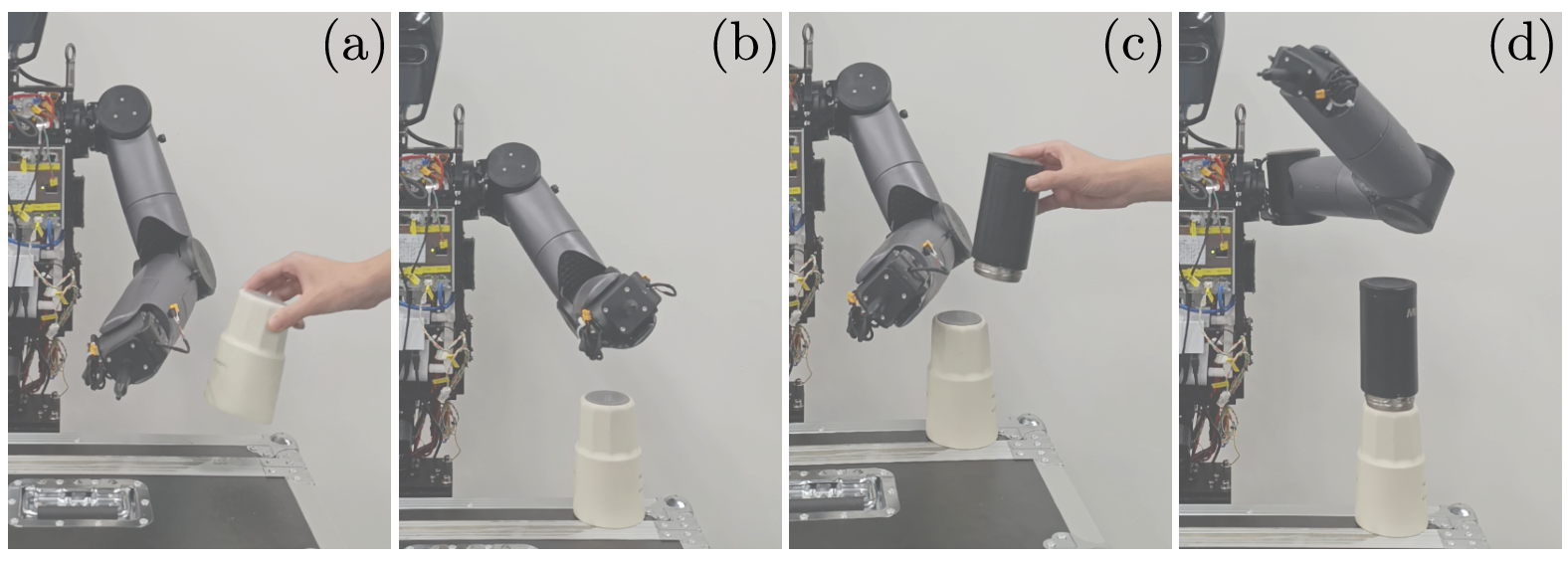}
    \caption{Illustration of {obstacles added during execution} in CASTOR. (a) An obstacle is introduced on the table. (b) The robot plans a collision-free motion in response to the first obstacle. (c) An additional obstacle is introduced into the scene. (d) The planner adapts to the updated environment and generates a new collision-free trajectory.}
    \label{fig:dynamic-obstacle}
\end{figure}

\begin{figure}
    \centering
    \includegraphics[width=0.75\linewidth]{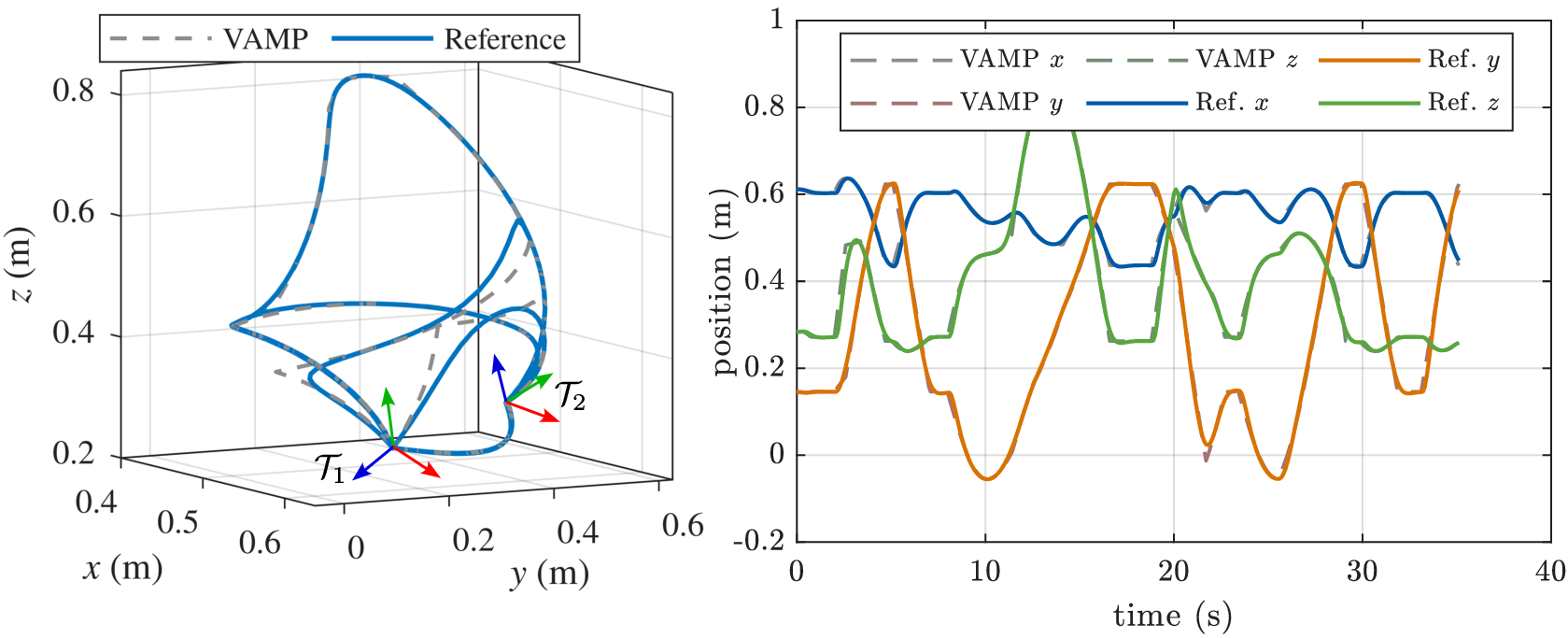}
    \caption{End-effector trajectories generated by VAMP and the corresponding reference trajectories, shown in 3D space (left) and over time (right).}
    \label{fig:ee_time}
\end{figure}

{\subsection{Moving Obstacles in Simulation}
A \SI{12}{\centi\meter}-edge-length box moves through the MuJoCo scene along randomized straight lines at $v \in \{0.1, 0.2, 0.3\}$\,m/s while the robot cycles three times between two goals above the table (20 trials per speed, braking enabled). Each trajectory passes through a randomly selected point in the workspace above the table, starts \SI{0.8}{\meter} away from that point, and keeps clear of the robot parts that cannot move (torso, head, and left arm). The point cloud of the box is sampled at \SI{10}{\hertz}, as on the real system. The sphere inflation uses $v_o = 0.3$\,m/s, giving $\Delta\rho = 63$\,mm. A trial fails if any robot sphere touches the box or if the task is not completed within \SI{30}{\second}. Table~\ref{tab:moving} reports the success rate, the reaction time (from the first blocking cloud update to the first braking command), the minimum clearance, and the replanning frequency.}

\begin{table}[t]
\centering
\caption{CASTOR with moving obstacles in simulation (mean $\pm$ std).}
\label{tab:moving}
\setlength{\tabcolsep}{3pt}
\renewcommand{\arraystretch}{1.15}
\begin{tabular*}{\linewidth}{@{\extracolsep{\fill}}ccccc@{}}
\toprule
\makecell{$v$\\{[m/s]}} &
\makecell{Success\\{[\%]}} &
\makecell{Reaction\\{[ms]}} &
\makecell{Min.\ clear.\\{[mm]}} &
\makecell{Replans\\{[1/s]}} \\
\midrule
0.1 & 75 & $150 \pm 76$ & $75 \pm 52$ & $1.10 \pm 1.33$ \\
0.2 & 60 & $72 \pm 16$  & $66 \pm 74$ & $1.20 \pm 1.30$ \\
0.3 & 55 & $103 \pm 70$ & $15 \pm 44$ & $0.94 \pm 0.97$ \\
\bottomrule
\end{tabular*}
\end{table}

{The success rate decreases from 75\% at 0.1\,m/s to 55\% at 0.3\,m/s. The mean minimum clearance drops from 75\,mm to 15\,mm, while the mean reaction time ranges from 72 to 150\,ms, corresponding to below two perception periods. Reactive MPC methods, which optimize a collision cost at every step, target this regime; the experiment characterizes the operating range of CASTOR rather than ranking it.

The 22 failed trials fall into two groups. In 14 trials, the box made contact with the robot. In 8 of these trials, the arm was still moving when the box reached it; in the other 6, the arm was already at rest and the box ran into it, since CASTOR does not predict obstacle motion beyond $v_o T_{\mathrm{lat}}$. In the remaining 8 trials, repeated replans did not find a path before the time limit, mostly because the box occupied the goal or the passage to it for several seconds.}
\section{Conclusion}

This paper introduced {CASTOR}, a {motion planning framework} that combines collision-aware inverse kinematics, VAMP-based global planning, and jerk-constrained trajectory optimization to enable real-time, dynamically feasible motion generation for high-DoF manipulators. {The TO uses the exact discretization of the hat-basis jerk model, and inter-sample bounds give margins under which the joint limits hold in continuous time; the torque limits are enforced on the reference with a margin for the feedback part of the command}. {Experiments} in simulation and on hardware demonstrate consistent real-time performance and smooth, constraint-compliant motion in dense, point cloud-based environments. {Collision avoidance is not part of the optimization, and safety with continuously moving obstacles is not guaranteed; in simulation, 55--75\% of the trials succeed for obstacle speeds of 0.1--0.3\,m/s.} Future work will {add collision constraints to the TO, for example through control barrier functions,} investigate more efficient global planning strategies and uncertainty-aware perception integration, and extend the approach to coordinated multi-arm manipulation.

\bibliographystyle{IEEEtran}
\bibliography{refs}

\vfill

\end{document}